\documentclass[letterpaper]{article}
\usepackage[preprint]{aaai2027}
\usepackage[hyphens]{url}
\usepackage{graphicx}
\usepackage{natbib}
\usepackage{caption}
\usepackage{amsmath}
\usepackage{amssymb}
\usepackage{booktabs}

\title{BlueprintAgent v2: Relation-Level Agent Control for Constructing Structural Digital Assets from Technical Drawings}
\author{Zhouyuan Xu, Chen Yang, Haoyang Zhao, Youquan He, Jiansheng Fan\corresponding, Chen Wang\corresponding}
\affiliations{Tsinghua University, Beijing, China\\
fanjsh@tsinghua.edu.cn, chwang@tsinghua.edu.cn}

\begin{document}

\maketitle

\begin{abstract}
Computable structural digital assets of existing buildings provide a physical substrate for embodied-agent environments, physics-grounded world modeling, and lifecycle digital twins.
Constructing these assets from scanned drawings remains largely manual because structural relations are distributed across high-resolution, information-dense sheets and jointly encoded by graphics, text, tables, and cross-view conventions.
Whole-sheet downsampling obscures fine-grained structural cues, while exhaustive high-detail reading exceeds finite visual-context and reasoning budgets and fragments cross-sheet interpretation.
We introduce \emph{BlueprintAgent v2}, which combines tool-augmented local reading with heterogeneous drawing interpretation to construct a project-level 3D asset with explicit topology and physical properties.
It compiles an asset specification into relation requirements whose stable identities direct selective inspection, delimit authorized revisions, and trigger revalidation of affected relations, closing the loop from drawing perception to verifiable asset completion.
Across 50 civil-engineering projects under matched conditions, BlueprintAgent v2 achieves 0.926 project-level relation F1, an absolute improvement of 0.165 over a v1-style reactive agent.
The resulting structural digital assets retain traceable source links and compile deterministically into OpenSees models.
\end{abstract}

\begin{figure}[t]
\centering
\includegraphics[width=0.98\columnwidth]{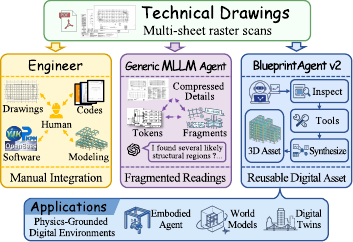}
\caption{Task-level comparison from multi-sheet raster drawings to a reusable structural digital asset. The center panel illustrates fragmented generic MLLM reading, while BlueprintAgent v2 coordinates inspection, tools, and cross-sheet synthesis to construct a 3D asset for OpenSees export and potential use in embodied agents, world models, and digital twins.}
\label{fig:teaser}
\end{figure}

\section{Introduction}

Project-specific structural digital assets of existing buildings provide a valuable physical and computational layer for embodied intelligence, physics-grounded world modeling, and lifecycle digital twins in real built environments.
Recent studies have used machine-readable building representations to support robotic navigation, inspection, and path planning \cite{tuomisto2026inspection,stuhrenberg2026gpp}.
Such assets expose coordinate frames, 3D topology, geometry, physical properties, and semantic component identities needed by task-grounded environments and physics-based models.
The present evaluation establishes this asset layer.
Figure~\ref{fig:teaser} summarizes this drawing-to-asset task and the resulting asset value.
With continued field observations and operational links, digital-twin architectures can connect project information to physical buildings and support building-level lifecycle applications \cite{schlenger2025reference,yoon2024virtual}.
Yet the structural information needed for such assets remains distributed across scanned, multi-sheet records of existing buildings, leaving project-level asset construction dependent on substantial engineering interpretation.
We study \emph{auditable structural digital asset construction}: building a reusable representation whose structural relations remain traceable to the drawings and valid under subsequent revision.

\begin{figure*}[t]
\centering
\includegraphics[width=0.98\textwidth]{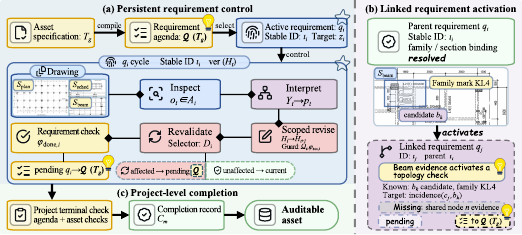}
\caption{(a) Each requirement retains its identifier through inspection, scoped revision, and revalidation. (b) New evidence can activate a linked requirement. (c) Project completion requires resolving all blocking requirements and passing the asset checks.}
\label{fig:control}
\end{figure*}

Technical drawings form a heterogeneous professional visual language.
Linework and symbols encode geometry and topology, annotations qualify nearby graphics, schedules define scoped physical properties, and complementary views constrain the same structural objects.
Large technical-drawing corpora illustrate the density and visual diversity of this material \cite{ajayi2023deeppatent2}, but the project-level difficulty is compositional: a locally correct symbol or string is useful only after its graphical attachment, drawing scope, coordinate frame, and cross-sheet component identity have been established.
Relation-defining cues may occupy a few pixels in a large sheet, while the clue that identifies the relevant region may occur on another sheet.
Constructing a structural digital asset therefore hinges on \textbf{cross-sheet structural synthesis}: heterogeneous local observations must be grounded in a common project frame, matched to persistent component identities, and assembled into a high-fidelity 3D representation with explicit topology, geometry, and physical properties.

Cross-sheet structural synthesis is inherently a sequential decision problem for a multimodal agent under partial observability.
Whole-sheet downsampling obscures dimension strings, thin structural lines, leader attachments, and small scope markers, whereas exhaustive high-resolution inspection consumes the visual-context budget and separates each crop from its sheet and project context.
At each step, the agent selects a sheet region and detail level.
Specialized computer-vision and optical-character-recognition (CV/OCR) tools localize graphical and textual content, while a multimodal large language model (MLLM) interprets that content with respect to drawing scope, coordinate frames, and project-level component identities.
The agent then updates the evolving 3D asset, traces which relations each interpretation supports, and schedules any resulting revalidation.
These choices couple active perception and heterogeneous semantic reasoning with scoped asset revision and verifiable completion.
A longer context still requires an explicit policy that connects each observation to a structural relation and revalidates conclusions affected by reinterpretation.

Tool-using and visual-document agents support sequential inspection, adaptive retrieval, and evidence-aware stopping \cite{yao2023react,wang2025vidorag,ji2026taprag}, while verification methods support iterative answer revision \cite{dhuliawala2024chain}.
Structural asset construction changes the controlled object: each local interpretation writes into a persistent, typed project state and may invalidate relations accepted from earlier views.
BlueprintAgent v2 addresses this coordination problem with relation requirements that persist across observation and revision, allowing the agent to connect each inspection with its structural target, authorized revision, affected conclusions, and completion condition.
It extends BlueprintAgent v1's conflict-triggered local rereading by compiling relation requirements before conflicts and using their stable identities to coordinate inspection, authorized revision, affected-relation revalidation, and completion \cite{xu2026blueprintagentv1}.

BlueprintAgent v2 constructs high-fidelity 3D structural digital assets with explicit topology, geometry, and physical properties under an asset specification (Figure~\ref{fig:control}).
For selected requirement \(q_i\), the agent interprets observation \(Y_t\) as proposal \(p_t\).
An accepted proposal produces \(H_{t+1}\), reopens requirements selected by \(D_i\), and leaves unrelated conclusions current.
Requirement predicate \(\phi_{\mathrm{done},i}\) and project completion record \(C_m\) separately govern relation resolution and asset completion.

We evaluate BlueprintAgent v2 on multi-sheet civil-engineering drawings and ground the empirical conclusions in this domain.
Across 50 projects, we compare BlueprintAgent v2 with a v1-style reactive agent under the same drawings, model, asset specification, output schema, scorer, and budgets, while a generic multimodal tool agent provides a common baseline.
BlueprintAgent v2 achieves 0.926 project-level relation F1, compared with 0.761 for the reactive agent and 0.366 for the generic tool agent.

\textbf{Our contributions are as follows:}
\begin{itemize}
    \item We formulate structural digital asset construction from technical drawings as sequential structured prediction under partial observability and finite observation budgets, with the output defined as a revisable project representation whose accepted relations remain source-traceable and explicitly valid.
    \item Building on the first generation's heterogeneous drawing interpretation, we introduce relation requirements compiled from the asset specification to guide selective inspection, authorized asset revision, affected-relation revalidation, and verifiable completion.
    \item A 50-project evaluation shows that BlueprintAgent v2 reaches 0.926 relation F1, improving by 0.165 over the matched reactive agent. Entity, attribute, and physical-property results measure asset fidelity, while deterministic invariant tests and computational checks evaluate the control semantics and resulting representation.
\end{itemize}

\section{Related Work}

\subsection{Technical Drawings and Drawing-to-Model Methods}

Visually rich document models establish strong page representations: LayoutLMv2 fuses text, layout, and visual features \cite{xu2021layoutlmv2}, Donut maps document images directly to structured text without an external OCR stage \cite{kim2022donut}, and DocKylin reduces redundant visual tokens in high-resolution documents \cite{zhang2025dockylin}.
These advances address page representation and detail retention, whereas in technical drawings the meaning of a label, dimension, or table row also depends on graphical attachment, view and scope, and agreement with other sheets.
DesignQA exposes failures in applying textual engineering requirements to graphical designs, while AECV-Bench reports persistent weaknesses in symbol counting, spatial reasoning, and drawing-grounded question answering \cite{doris2025designqa,kondratenko2026aecvbench}.

Drawing digitization has consequently progressed from element perception toward explicit relations.
ViRED predicts circuit--table correspondences \cite{gu2024vired}, and DTRT extracts symbols, text, connections, and qualified hyper-relations from high-resolution engineering diagrams \cite{bai2026dtrt}.
Legend-aware P\&ID processing binds local symbols to project-specific typicals and rules \cite{shteriyanov2025typicals}, while recent pipelines infer process graphs from complete diagrams \cite{zhu2026processgraphs,sturmer2025graphs}.
These systems establish the relational character of technical-drawing semantics.
BlueprintAgent v2 advances from a diagram-level relation graph to a structural digital asset whose identities and relation validity persist across observations and later revisions.

Vector CAD research strengthens this perceptual foundation through point- and line-based representations \cite{liu2024symbolpoints,wei2025pointline}, large architectural benchmarks \cite{luo2025archcad,zhao2025architecad}, and text--primitive alignment \cite{gong2026textcad}.
Surveys describe a broader shift from graphics and text recognition toward graph-aware digitization \cite{moreno2019digitisation,jamieson2024review}. Representative engineering pipelines reconstruct symbols, text, connections, and topology \cite{elyan2020symbols,jamieson2020text,mani2020automatic,paliwal2021digitizepid,kim2022endtoendpid}, while CAD models add panoptic, graph-attention, and transformer context \cite{fan2021floorplancad,zheng2022gatcadnet,fan2022cadtransformer}.
Multi-stage vision-language interpretation further addresses dense multi-view annotations \cite{khan2025multistage}, and VectorGraphNET uses geometric graphs to segment technical-drawing primitives \cite{carrara2025vectorgraphnet}.
These methods make increasingly rich sheet-level semantics machine-readable.
BlueprintAgent v2 extends this progression by testing relation validity throughout the revision of a multi-sheet project asset.

CAD2Program moves from drawing interpretation to a generated 3D parametric program \cite{wang2025cad2program}.
BlueprintAgent v2 instead targets a revisable multi-sheet structural digital asset with persistent identities, distinct entity and attribute scopes, explicit drawing-to-project transforms, and local invalidation after later changes.
The method contribution is relation-level control of the observation-to-state lifecycle.
For the structural testbed, those relations form the structural digital asset, and OpenSees provides one deterministic downstream test of computability.

\subsection{Multimodal Document Agents and Active Inspection}

ReAct interleaves reasoning and environmental actions, while Toolformer learns when and how to invoke external APIs \cite{yao2023react,schick2023toolformer}.
Visual-document agents then make information access adaptive: ViDoRAG iterates retrieval and reasoning \cite{wang2025vidorag}, and hybrid retriever evolution changes retrieval orchestration across reasoning steps \cite{yao2026retriever}.
Doc-V$^*$ actively fetches pages, aggregates observations in structured working memory, and learns when further evidence seeking is useful for multi-page document VQA \cite{zheng2026docvstar}.
TAP-RAG is the closest policy-side neighbor: its executable policy controls document-graph expansion, selective page-image inspection, evidence fusion and support thresholds, structural operations, and abstention for long-document multimodal QA \cite{ji2026taprag}.

BlueprintAgent v2 builds on task-aware acquisition, support assessment, and stopping by controlling a persistent structural state throughout its lifetime.
Document agents organize evidence for a supported answer or query-level abstention.
BlueprintAgent v2 instead compiles an asset specification into persistent relation requirements whose supporting drawing regions may initially be unknown. A stable relation identity jointly directs inspection, constrains which asset entities and attributes may change, and reopens accepted relations whose identity, coordinate frame, or scope dependency has changed.
Completion evaluates the consistency of the full structural digital asset.

\subsection{Mutable State, Verification, and Relation Control}

Reflexion uses verbal feedback across agent trials, whereas Chain-of-Verification plans independent checks before revising an answer \cite{shinn2023reflexion,dhuliawala2024chain}. Selective prediction formalizes calibrated deferral under uncertain coverage \cite{geifman2017selective}.
Active perception and planning under partial observability establish that sensing actions should depend on task state and uncertainty \cite{bajcsy1988active,kaelbling1998planning}.
For maintained structured state, provenance records how accepted outputs derive from inputs \cite{green2007provenance}, while truth-maintenance systems record justifications and determine which conclusions remain supported as assumptions or contexts change \cite{dekleer1986atms}.

BlueprintAgent v2 combines provenance and truth-maintenance principles with prospective visual inspection.
One stable relation identity links high-resolution observation to authorized revision of a versioned structural state.
The relation requirement also selects admissible observations, identifies conclusions affected by a state change, and contributes to project completion.

\subsection{Structural-Engineering Agents and Concurrent Systems}

Concurrent StructureClaw organizes structural-engineering requests through governed skills, typed tools, shared traceable artifacts, executable analysis, repair, and workflow-level assertions \cite{qin2026structureclaw}.
This close system-level neighbor addresses governed structural-engineering execution.
Its published evaluation emphasizes governed skill/tool execution and assertions over the readiness and coherence of an artifact chain spanning model construction through solver execution and reporting.
BlueprintAgent v2 studies the cross-layer referential invariant needed to preserve drawing-grounded relation validity while such an artifact is constructed through selective observation and later revision.

BlueprintAgent v1 \cite{xu2026blueprintagentv1} supplies the closest baseline: it shares local CV/OCR inspection, heterogeneous drawing interpretation, source-linked project state, validators, and executable delivery, but initiates targeted rereading after an explicit candidate-model conflict.
The v2-specific increment is prospective relation control.
Before conflicts arise, the asset specification is compiled into relation requirements.
Each requirement keeps a stable identity across observations, carries an authorized revision scope, selects affected relations after scope or identity changes, and contributes to asset completion.

\section{Problem Formulation}

Let \(P\) be the supplied set of scanned technical-drawing sheets for one project, \(g\) an asset-construction scenario, \(M\) an MLLM, \(\mathcal{U}\) a set of perception and graph tools, and \(B\) a resource budget.
At step \(t\), the agent maintains a project-state graph \(H_t\) built from partial observations.
We represent \(H_t\) as an attributed, hyper-relational graph over source records, coordinate frames, structural entities, typed relations, validation events, and task states.

We distinguish three information layers.
A \emph{drawing observation} is a bounded tool return indexed by a source record, page or region, detail level, modality, and extracted content.
Once validation accepts an observation for a relation, it becomes \emph{support} for that relation.
The retained source links and revision context form an inspectable record for each accepted relation.
This distinction separates what the agent sees, what supports a structural conclusion, and what later makes that conclusion auditable.

The project-state graph \(H_t\) is an explicit, revisable structural digital asset that represents the building properties required by scenario \(g\).
Its authoritative serialization is the \emph{canonical asset representation}.
Every accepted entity or relation points to locatable source support and records which conclusions depend on it.
Drawing-to-project transforms align planar coordinates, level and band relations establish vertical extent, schedule and note bindings attach normalized physical properties, and cross-sheet identity links assemble these elements into project-level 3D topology.
Four properties define a valid structural digital asset.
\emph{Structural explicitness} requires typed entities, attributes, and relations, while \emph{source traceability} links accepted content to locatable drawing regions.
\emph{Revision integrity} revalidates related conclusions after relevant changes, and \emph{verifiable completion} gives every essential relation a checkable outcome.
In the evaluated structural-modeling scenario, the MLLM proposes source-supported revisions, while deterministic compilers translate validated content into task-specific computational representations.
The implemented physics compiler maps nodes, elements, sections, materials, and boundary data into an OpenSees \texttt{.tcl} FEM with identifiers consistent with \(H_t\).
The canonical asset representation includes the structured asset, source links, scoped open relations, validation records, and a derived 3D view.
Downstream computational representations are reported separately.
Projects requiring additional interpretation retain the partial asset and its explicitly scoped open relations and remain in end-to-end evaluation.

The scenario is represented by an asset specification
\begin{equation}
T_g=(\mathcal{E}_g,\mathcal{R}_g,\mathcal{A}_g,\mathcal{V}_g,\mathcal{B}_g),
\end{equation}
where \(\mathcal{E}_g\), \(\mathcal{R}_g\), and \(\mathcal{A}_g\) specify required entity types, relations, attributes, and support conditions.
\(\mathcal{V}_g\) contains deterministic validation checks, and \(\mathcal{B}_g\) specifies task-level limits instantiated by runtime budget \(B\).
BlueprintAgent v2 expands \(T_g\) into an agenda of relation requirements \(\mathcal{Q}(T_g)\).
A relation requirement
\begin{equation}
q_i=(\iota_i,z_i,\phi_i,A_i,\Omega_i,D_i,\tau_i)
\end{equation}
contains stable identity \(\iota_i\), target \(z_i\), acceptance and completion predicates \(\phi_i=(\phi_{\mathrm{acc},i},\phi_{\mathrm{done},i})\), eligible actions \(A_i\), authorized scope \(\Omega_i\), affected-relation selector \(D_i\), and terminal policy \(\tau_i\).
Drawing marks may denote component families, so instance relations in \(H_t\) use project-unique identifiers grounded by project coordinates and level context.
Each requirement carries a state \(\sigma_t(q_i)\in\{\texttt{pending},\texttt{active},\texttt{resolved},\texttt{review}\}\).

For the selected \(q_i\), the runtime chain is
\begin{equation}
\begin{aligned}
o_t&\in A_i,\quad Y_t=\operatorname{Execute}(o_t),\\
p_t&=\operatorname{Interpret}(Y_t,q_i,H_t).
\end{aligned}
\end{equation}
The guarded transition accepts \(p_t\) within \(\Omega_i\) under \(\phi_{\mathrm{acc},i}\), produces \(H_{t+1}\), and returns requirements in \(D_i(H_t,H_{t+1})\) to \texttt{pending}.
The cross-layer referential invariant records the same \(\iota_i\) and decision-time \(\operatorname{ver}(H_t)\) across observation, proposal, transition, and invalidation.
Completion record \(C_m\) references the constituent requirement states, certified graph versions, and asset checks.

For an execution trajectory \(\xi\), the agent policy balances correctly resolved relations against observation cost:
\begin{equation}
\begin{aligned}
\max_{\pi}\quad
&\mathbb{E}\!\left[\operatorname{CorrectRelations}(T_g,H_\xi)\right]\\
&-\lambda\operatorname{Cost}(\xi).
\end{aligned}
\end{equation}
A revision becomes eligible for \texttt{resolved} status when it has the required support, closed dependencies, a valid coordinate transform, and passed validation checks.
This objective organizes the reported accuracy and resource-efficiency measures, while the validation gates enforce admissible state transitions.

\section{BlueprintAgent v2}

\subsection{Overview: A Relation-Guided Agent Loop}

BlueprintAgent v2 alternates active inspection, cross-modal interpretation, guarded structural revision, and requirement transition over \(H_t\) and \(\mathcal{Q}(T_g)\).
CV/OCR tools localize content, the MLLM constructs \(p_t\), and deterministic guards enforce \(\Omega_i\), \(\phi_{\mathrm{acc},i}\), and affected-relation selection.
Figure~\ref{fig:control} shows this loop and the distinct activation of linked requirements.

\paragraph{Running example.}
Drawing mark \texttt{KZ4} denotes a column family: a plan localizes instance \(c_j\), and its schedule supplies the family-scoped \(400\times400\) section.
A \texttt{KL4} beam mark activates linked topology requirement \(q_j\) for candidate \(b_k\).
It remains \texttt{pending} until project-frame node, level, and endpoint information establish incidence.

\subsection{Specification-Compiled Relation Requirements}

BlueprintAgent v2 compiles the asset specification into independently checkable requirements before conflicts arise.
Their stable identities preserve structural targets across views and tools, associate proposals with authorized fields, and identify conclusions affected by later changes.
Resolved requirements retain their support and validation context.
A matched change returns \(q_i\) to the agenda while unrelated conclusions remain current.

Predefined rules instantiate requirements from the fixed taxonomy in \(T_g\) as views, schedules, or scope qualifiers emerge, recording each trigger and parent link.
Activation creates a new \texttt{pending} requirement.
Revalidation returns an affected resolved requirement to \texttt{pending}.

\subsection{Agent Inspection and Cross-Modal Interpretation}

For each pending relation requirement, the agent chooses a page or region, an appropriate detail level, and a perception tool under the remaining budget.
The policy ranks these actions by expected progress and cost, while the selected relation requirement fixes the structural target and authorized revision scope.
This preserves cross-sheet task context as the agent moves between project-level routing views and focused visual or textual observations.

The MLLM interprets \(Y_t\) with \(q_i\), drawing scope, coordinate frame, and \(H_t\) to produce \(p_t\).
Plans establish position and local labels.
Elevations and sections establish vertical extent, while schedules and notes attach physical properties.
Persistent identities and deterministic transforms integrate these descriptions into project-level 3D topology.

\begin{figure*}[t]
\centering
\includegraphics[width=\textwidth]{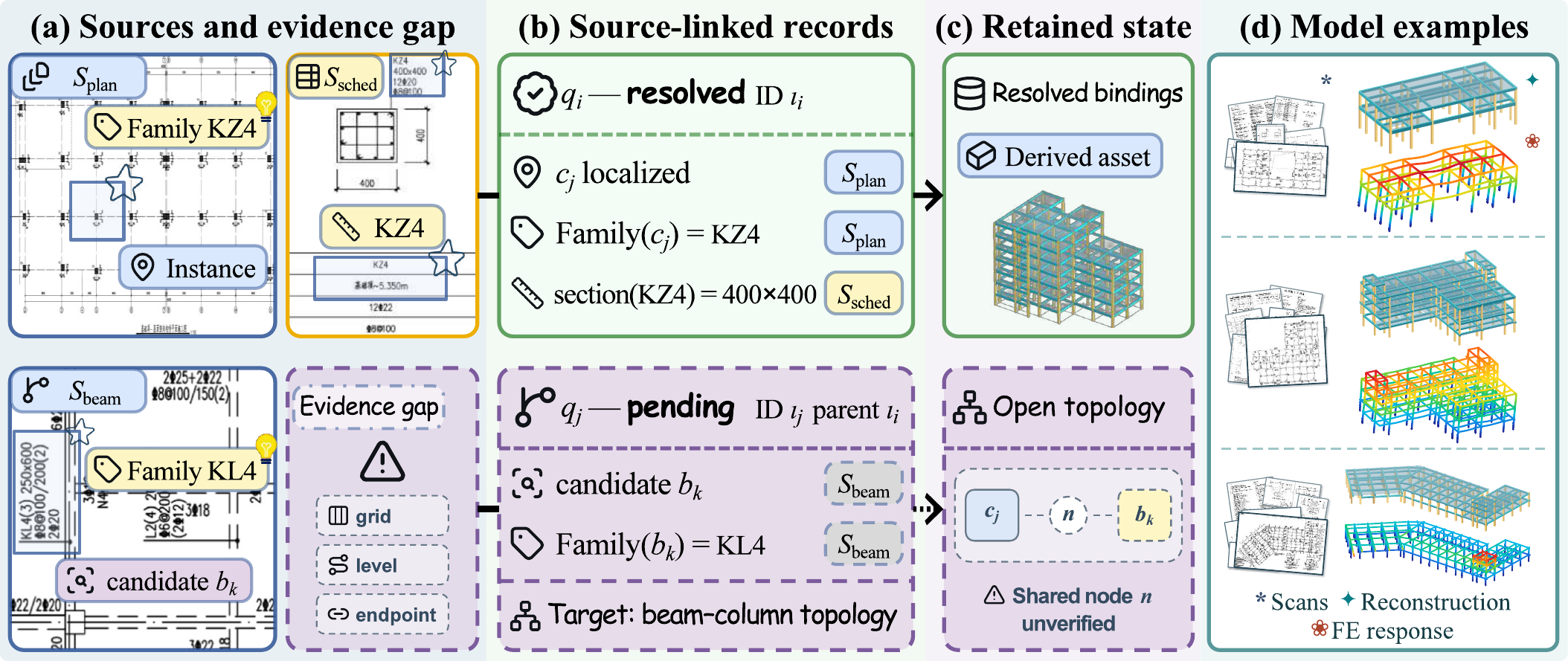}
\caption{(a) The plan and schedule establish the column section. (b) Each relation links to its sources. (c) The beam--column connection remains open until a shared node is verified. (d) Examples show reconstructed models and finite element responses.}
\label{fig:case}
\end{figure*}

Figure~\ref{fig:case} shows the \texttt{KZ4} localization and section bindings as resolved, while the candidate \texttt{KL4} topology remains open until shared-node information is established.

\subsection{Authorized Asset Revision and Dependency Revalidation}

The MLLM emits \(p_t\) with its support, target, \(\iota_i\), and expected \(\operatorname{ver}(H_t)\).
The guard accepts it within \(\Omega_i\) under \(\phi_{\mathrm{acc},i}\), produces \(H_{t+1}\), and uses \(D_i\) to reopen affected requirements.
Proposals awaiting additional support preserve \(H_t\) and guide the next inspection.

\subsection{Verification and Completion}

The agent consults the updated agenda after each proposal.
A requirement resolves under \(\phi_{\mathrm{done},i}\).
The project becomes ready when all registered blocking requirements resolve and asset checks pass, producing \(C_m\).
Open relations and resource-bounded state remain scoped in the asset, and a deterministic OpenSees compiler separately evaluates one derived computational representation.

\section{Experiments}

\subsection{Experimental Setup}

We evaluate BlueprintAgent v2 on 50 independent multi-sheet civil-engineering projects.
The projects vary in cross-sheet dependency, source dispersion, drawing scope, and scan quality.
The adjudicated ground truth represents project-level topology, member bindings, scope, schedules, section dimensions, reinforcement, and material properties.
Development and evaluation projects are disjoint. Two annotators label relations independently.
Projects are the independent statistical units, and all reported averages weight projects equally.

The main comparison asks whether prospective relation-level control improves asset construction under a matched resource setting.
We compare a generic multimodal tool agent, a reactive agent that initiates targeted revision when validation exposes a conflict, and BlueprintAgent v2, which organizes inspection and revision prospectively around relation requirements.
All three agents use the same drawings, model (\texttt{gpt-5.6-sol}, medium reasoning), asset specification, output schema, resource limits (160 visual reads, 2,000 tool calls, and 14,400\,s per project), failure/retry policy, and scoring procedure.
The reactive agent and v2 are each run twice per project, and the generic tool agent is run once.

Project-level macro relation F1 is the primary metric.
Entity F1 and end-to-end attribute F1 measure structural coverage and semantic fidelity, while a dedicated physical-property F1 isolates the computation-relevant engineering attributes of the resulting asset.
Project ground truth covers terminal asset content. Deterministic tests use independently specified counterfactual outcomes to verify revision scope, relation revalidation after relevant changes, and terminal decisions under complete or budget-limited project states.
They also test whether observation, revision, revalidation, and completion remain linked to the originating relation requirement.
For the controller comparison, we average the two runs within each project before computing the equal-weight project macro scores.
Canonical matching preserves relation type, arguments, topology, scope, and coordinate binding. Omitted required relations count as false negatives.

\subsection{Main Results: Broad Gains under Matched Budgets}

\begin{table*}[t]
\centering
\begin{tabular}{lrrrr}
\toprule
Condition & Rel. F1 \(\uparrow\) & Entity F1 \(\uparrow\) &
Attribute F1 \(\uparrow\) & Physical F1 \(\uparrow\) \\
\midrule
Generic tool agent
& 0.366 & 0.581 & 0.424 & 0.472 \\
Matched reactive agent (v1-style)
& 0.761 & 0.789 & 0.813 & 0.826 \\
BlueprintAgent v2
& \textbf{0.926} & \textbf{0.935} & \textbf{0.929} & \textbf{0.951} \\
\midrule
Absolute gain vs.\ reactive
& \(+\)0.165 & \(+\)0.146 & \(+\)0.116 & \(+\)0.125 \\
Remaining-error reduction
& 69.0\% & 69.2\% & 62.0\% & 71.8\% \\
\bottomrule
\end{tabular}
\caption{Mean F1 across 50 equally weighted projects with matched drawings, model, asset specification, and budgets. Bold marks the best score in each column.}
\label{tab:main}
\end{table*}

BlueprintAgent v2 reaches 0.926 project-level relation F1, compared with 0.761 for the matched reactive controller and 0.366 for the generic tool agent.
The mean BlueprintAgent v2 versus reactive improvement is 0.165, the paired median is 0.152, and the 95\% project-bootstrap interval is \([0.137,0.192]\).
The gain extends across the asset: entity, attribute, and physical-property F1 rise by 0.146, 0.116, and 0.125, reducing the corresponding remaining errors by 69.2\%, 62.0\%, and 71.8\%.
The relation score reduces the remaining error by 69.0\%.

To test whether the gains extend beyond task decomposition, we compare BlueprintAgent v2 with a strong checklist agent on five projects (Table~\ref{tab:checklist}). Both agents use the same detailed task plan, model, tools, domain rules, validators, and budget. We average the two runs per agent on each project before computing the mean across projects.
BlueprintAgent v2 achieves higher mean relation F1 on all five projects, raising the overall mean from 0.819 to 0.881 while reducing visual reads, asset-construction tool calls, and runtime.
All 20 runs reach \texttt{ready} status.
OpenSees export and model loading each succeed in 9/10 checklist runs and 10/10 v2 runs.

\begin{table}[t]
\centering
\begin{tabular}{lrr}
\toprule
Metric (5 projects, 10 runs/cond.) & Checklist & v2 \\
\midrule
Project-level relation F1 \(\uparrow\) & 0.819 & \textbf{0.881} \\
Visual reads per run \(\downarrow\) & 58 & \textbf{45} \\
Asset-construction tool calls \(\downarrow\) & 684 & \textbf{640} \\
Runtime per run (s) \(\downarrow\) & 3,800 & \textbf{2,600} \\
OpenSees export \& load success & 9/10 & \textbf{10/10} \\
\bottomrule
\end{tabular}
\caption{Controlled comparison against a strong checklist agent under a shared task plan, model, toolset, and budget.}
\label{tab:checklist}
\end{table}

\subsection{Interpreting the Cross-Metric Profile}

The metric profile clarifies where relation-level control contributes.
Entity F1 measures whether the asset contains the required structural objects, while attribute and physical-property F1 evaluate whether those objects carry the correct semantic and engineering values.
Relation F1 adds the project structure: member identity, incidence, scope, schedule binding, and cross-sheet topology must agree after normalization.
BlueprintAgent v2 improves all four measures under the same terminal assets.
The gains therefore reflect a broader improvement than either object detection or physical-property extraction alone.

Physical-property F1 reaches 0.951, the highest absolute score, while relation F1 remains the most demanding measure at 0.926.
This ordering is consistent with the task structure.
A section or material value may be legible within one schedule region, whereas a relation becomes correct only when local readings are attached to the correct component, coordinate frame, level, and project scope.

\subsection{Mechanism Analysis}

To isolate control invariants from MLLM stochasticity, we evaluate 15 deterministic counterfactual tests covering identity continuity (2), authorized revision scope (4), affected-relation reopening (1), and project closure or budget-bounded termination (8).
The controller matches the expected state transition in all 15 cases: out-of-scope edits are rejected without mutating unrelated bindings, frame or family updates reopen dependent relations while leaving disjoint ones resolved, and premature closure is blocked whenever a registered blocking requirement remains unresolved.
In replays with unified versus disconnected identifiers, only unified identifiers preserve a traceable link across inspection, revision, revalidation, and completion.

\subsection{Representative Cross-Sheet State}

Figure~\ref{fig:case} illustrates how the controller retains resolved information while localizing an open relation.
The plan establishes column instance \(c_j\) and its \texttt{KZ4} family identity.
The schedule then binds the \(400\times400\) section to that family, producing a resolved source-linked record that enters the derived asset.
The beam crop identifies candidate \(b_k\) and its \texttt{KL4} family, which activates linked topology requirement \(q_j\).
The available views do not yet establish shared node \(n\), so the controller preserves the column and section bindings while keeping only the beam--column incidence relation open.

This state illustrates the practical role of requirement identity.
The next inspection targets the specific missing structural predicate, replacing a general project reread.
Any accepted update is limited to the linked topology relation, and its completion can be checked against grid, level, and endpoint information.
Resolved bindings remain usable throughout this process.

\subsection{Asset Validation and Error Analysis}

The 0.951 physical-property F1 evaluates section dimensions, reinforcement, material grades, and elastic properties required by the structural asset specification.
The canonical representation is also checked for schema integrity, persistent identifiers, coordinate frames, 3D topology, geometry, source links, and serialization stability before deterministic OpenSees compilation.
The remaining v2 error is larger for relation structure than for physical properties, with gaps to perfect F1 of 0.074 and 0.049, respectively.
The principal remaining challenge therefore lies in cross-sheet identity, scope, and topology assembly.

The asset checks and OpenSees compilation examine two complementary properties.
Asset checks verify that the canonical representation is internally connected, reloadable, and explicit about coordinates, topology, geometry, and physical values.
The compiler then consumes the accepted nodes, members, sections, materials, and boundary data without changing the source asset; loading the compiled script in OpenSees confirms executable model assembly, whereas physical validity under engineering load cases requires separate structural verification.

The joint relation and physical-property gains show that v2 improves both structural assembly and the engineering content carried by the resulting asset.

\section{Scope and Broader Impact}

The evaluation establishes a civil-engineering asset layer with project topology, geometry, physical properties, source traceability, and controlled revision.
This representation can seed structural scenes for embodied inspection and construction agents, provide physical parameters for learned-dynamics and response-modeling workflows, and connect retrofit or lifecycle records to persistent building identities.
These uses share the same requirement: a project-level structural state that remains computable and traceable as information changes.

Asset specifications define the required resolution for each use case.
Source localization, coordinate recovery, and validation design then determine how reliably the drawings populate that specification.
Engineering deployment combines the resulting asset with project-specific physical, safety, and code checks.
Access controls protect sensitive facility records while preserving the source links needed for authorized technical use.

\section{Conclusion}

BlueprintAgent v2 turns heterogeneous, distributed drawing observations into auditable structural digital assets.
Stable relation identities connect selective inspection, authorized revision, affected-relation revalidation, and completion under one cross-layer referential invariant.
Across 50 projects, the method reaches 0.926 relation F1, improving by 0.165 over matched reactive control while attaining 0.951 physical-property F1.
These results establish relation-guided agent control as a practical path from multi-sheet drawings to reusable computational structural representations, including OpenSees models.

\section*{Acknowledgments}
This work was supported by the National Key R\&D Program of China (Grant No.~2024YFC3808400) and Beijing Natural Science Foundation (Undergraduate ``Qiyan'' Program, Grant No.~QY26402).

\bibliography{references}

\end{document}